\documentclass{article}

\usepackage[accepted]{icml2026}
\usepackage{microtype}
\usepackage{graphicx}
\usepackage{booktabs}
\usepackage{amsmath}
\usepackage{amssymb}
\usepackage{xcolor}
\usepackage{amsthm}
\usepackage{multirow}
\usepackage{url}
\usepackage[hidelinks]{hyperref}

\newtheorem{definition}{Definition}[section]

\newcommand{\epibert}{\textsc{EpiBERT}}
\newcommand{\sae}{\textsc{SAE}}
\newcommand{\saes}{\textsc{SAE}s}
\newcommand{\cds}{\textsc{CDS}}
\newcommand{\gc}{\textit{GC}}
\newcommand{\eg}{\emph{e.g.},\ }

\newcommand{\bvec}[1]{\boldsymbol{#1}}

\icmltitlerunning{Sparse Autoencoders Find Causal, Lineage-Specific Context Features in Chromatin Foundation Models}

\begin{document}

\twocolumn[
\icmltitle{Sparse Autoencoders Find Causal, Lineage-Specific Context Features\\
           in Chromatin Foundation Models}
\begin{icmlauthorlist}
  \icmlauthor{Nicole Ching}{aff1}
  \icmlauthor{Ayushi Mehrotra}{aff1}
\end{icmlauthorlist}
\icmlaffiliation{aff1}{California Institute of Technology, Pasadena, California}
\icmlcorrespondingauthor{Nicole Ching}{nching@caltech.edu}
\icmlkeywords{mechanistic interpretability, sparse autoencoders,
  chromatin accessibility, epigenomics, tissue-specific regulation,
  ATAC-seq, foundation models, ICML 2026}
\vskip 0.3in
]

\printAffiliationsAndNotice{}

\begin{abstract}
Sparse autoencoders (SAEs) have produced important insights in language model interpretability, but their utility on transformers trained on scientific data remains underexplored. We extend the SAE-plus-causal-intervention toolkit to an epigenomics foundation model, EpiBERT, and ask whether it internally encodes a biologically meaningful contrast: in vitro (cell line) vs.\ in vivo (primary tissue) chromatin context.
We train layer-wise Sparse Autoencoders (\saes{}) with BatchTopK activations across six matched ATAC-seq conditions spanning blood, liver, and lymph lineages, introduce the \emph{Context Divergence Score} (\cds{})---a contrastive $t$-statistic applicable to any probed transformer---to identify context-specific features, and validate them through causal ablation, linear context-steering, and three-level biological annotation (ChromHMM, HOMER, GO:BP).
We find a depth-stratified context representation: context-specific features grow 3.8-fold from early to late layer (57 $\to$ 215 Bonferroni-significant), mirroring the late-layer concentration of high-level features in language model SAEs. Causal ablation of CDS-selected features yields a large effect, context-steering closes 11.2\% of the prediction gap at $4.5{\times}$ above random, and biological annotation grounds the discovered features in lineage-defining transcription factors. These results demonstrate that the SAE methodology transfers cleanly from language to genomics, and that CDS provides a general primitive for identifying contrastive concepts in any probed transformer. Code is available at
\url{https://github.com/nicoleching515/gene_expression_predictions}
\end{abstract}
%%=============================================================================
\section{Introduction}
\label{sec:intro}
%%=============================================================================

The past decade has produced a wave of genomics foundation models trained
on DNA sequence, epigenomic signal, or both
\citep{zhou2015predicting,avsec2021enformer,ji2021dnabert,
nguyen2024hyenadna,dalla2023nucleotide}.
These models achieve state-of-the-art performance on regulatory element
prediction, variant effect scoring, and gene expression forecasting.
Yet a fundamental tension underlies their deployment:
% Yet a fundamental tension underlies their clinical application:
training data comes predominantly from immortalised cell lines, while the settings
of greatest clinical interest involve primary tissues with physiological
chromatin states that differ substantially from those of cell lines.
Cell lines exhibit aberrant epigenomes shaped by transformation, long-term
culture, and clonal selection.
ENCODE has generated extensive ATAC-seq data for both cell lines (\eg
K562, HepG2, GM12878) and matched primary tissues (\eg hematopoietic stem
cells, liver tissue, naive B cells), providing a natural paired axis of
biological variation.
If a chromatin model's internal representations conflate these two regimes,
predictions trained on cell-line data may systematically fail to
generalise---a concern with direct consequences for variant interpretation,
regulatory annotation, and drug target identification.

This question matters beyond a particular biological application. SAE-based interpretability has rapidly become a standard methodology for analyzing transformer internals, with most work to date focused on language models. Whether the empirical regularities observed there---monosemantic feature dictionaries, depth-stratified concept hierarchies, causally manipulable representation subspaces---transfer to transformers trained on fundamentally different data modalities is an open question with broad implications for the generality of the SAE framework. Genomics foundation models, with their well-characterized inputs (DNA, ATAC-seq) and biologically grounded ground-truth concepts (cell lineages, regulatory elements, transcription factor identity), offer a particularly tractable test bed.

Mechanistic interpretability \citep{elhage2021mathematical,olah2020zoom}
offers tools to locate specific internal features responsible for encoding
given concepts. Specifically, sparse autoencoders (\sae{}) 
\citep{bricken2023monosemanticity,cunningham2023sparse,templeton2024scaling}
decomposes dense transformer activations into an over-complete set of
approximately monosemantic features, enabling fine-grained analysis of
model computations.
This framework has produced important insights in language model
interpretability but has never been applied to an epigenomics foundation
model.

\paragraph{This work.}
We apply \saes{} with BatchTopK activations \citep{bussmann2024batchtopk}
to \epibert{}, probing three layer depths across six matched ATAC-seq
conditions spanning three tissue lineages.
We introduce the \cds{}, a contrastive $t$-statistic, to score
context-specific features, validate them causally via targeted ablation
and context-steering, and provide three-level biological annotation via ChromHMM
% and provide full biological annotation via ChromHMM
state mapping, HOMER \citep{heinz2010simple} TF motif enrichment, and
GO:BP enrichment (rGREAT; \citealt{mclean2010great}).
Together these provide the first mechanistic and biological characterisation
% Together these create the first mechanistic and biological characterisation
of context encoding in an epigenomics foundation model.

\paragraph{Contributions.}
\begin{enumerate}
\item We extend SAE-based mechanistic interpretability beyond language models to an epigenomics foundation model, demonstrating that the standard methodology (BatchTopK SAEs, causal ablation, linear feature steering) transfers cleanly to a new data modality.\item The \cds{} metric: a statistically principled, contrastive feature scoring method applicable to any probed transformer, with explicit Bonferroni-corrected significance criteria and aggregate cross-condition scoring.\item Strong causal evidence (Cohen's $d{=}1.79$, $p{=}2.98{\times}10^{-8}$) that CDS-selected features mediate prediction differences, with linear context-steering closing 11.2\% of the prediction gap as a working representation-engineering intervention.
\item Three-level biological annotation (ChromHMM, HOMER, GO:BP) confirms discovered features capture lineage-defining biology (HNF4A/FOXA2 in liver, SPI1/RUNX1 in blood, EBF1/PAX5 in lymph), providing ground-truth validation of SAE feature interpretability in a non-language domain.
\item Depth stratification: context-specific feature count grows 3.8-fold from early to late layer, mirroring the late-layer concentration of high-level features in language model SAEs and providing cross-domain evidence for this regularity.
\end{enumerate}
%%=============================================================================
\section{Related Work}
\label{sec:related}
%%=============================================================================

\paragraph{Epigenomics foundation models.}
Enformer \citep{avsec2021enformer} extended Basenji to model long-range
chromatin interactions over 200\,kb windows using multi-head self-attention.
Hyena-DNA \citep{nguyen2024hyenadna} and Nucleotide Transformer
\citep{dalla2023nucleotide} scale to full-genome resolution.
These models are evaluated predominantly on held-out cell types or genetic
variants, with limited attention to in vivo generalisation or to the internal representations that mediate it.
% These models are evaluated predominantly on held-out cell types or genetic
% variants, with limited attention to in vivo generalisation.

\paragraph{Mechanistic interpretability and SAEs.}
The superposition hypothesis \citep{elhage2022toy} proposes neural networks
pack more features than dimensions by exploiting approximate sparsity.
\saes{} operationalise this via sparse, near-monosemantic feature
dictionaries \citep{bricken2023monosemanticity,cunningham2023sparse,
templeton2024scaling}.
BatchTopK \citep{bussmann2024batchtopk} stabilises \sae{} training by
enforcing a fixed per-sample $L_0$ without auxiliary losses.
Recent work has begun extending SAEs beyond language models to vision transformers and other scientific data modalities, examining whether the empirical regularities observed in LM SAEs (monosemanticity, depth-stratified concepts, causal steerability) generalize.
Causal methods---activation patching and representation engineering---have
validated features in language models \citep{meng2022locating}, and our work extends this validation regime to a transformer trained on chromatin accessibility signal.
% but \ayushi{their application to genomics foundation models remains open}.

\paragraph{Interpretability in regulatory genomics.}
Saliency maps and in silico mutagenesis \citep{linder2022interpreting},
activation maximisation \citep{novakovsky2023obtaining}, and linear probing
\citep{tenney2019bert} identify input-space features but do not
characterise the internal feature space of the model.
Our work operates at the sparse feature dictionary level, enabling causal
interventions and multi-modal biological annotation inaccessible to
input-attribution approaches.
%%=============================================================================
\section{Background}
\label{sec:background}
%%=============================================================================

\subsection{\epibert{}}

\epibert{} is a BERT-style transformer encoder taking a 131,072\,bp genomic
window tiled into non-overlapping bins.
Each bin is represented by a one-hot DNA sequence embedding projected to a
$d$-dimensional vector, augmented by a scalar ATAC-seq signal (library-size
normalised read depth).
The model is pre-trained to predict per-bin chromatin accessibility across ENCODE cell types, with hidden dimension $d{=}1024$ at all layers.
% Pre-trained to predict per-bin chromatin accessibility across ENCODE cell
% types, with hidden dimension $d{=}1024$ at all layers.
We denote total depth as $L$ and analyse the pre-trained checkpoint at
training step 45.

\subsection{Sparse Autoencoders with BatchTopK}

An \sae{} reconstructs $\bvec{h}{\in}\mathbb{R}^d$ via:
\begin{equation}
  \hat{\bvec{h}} = W_{\mathrm{dec}}\,\sigma_k\!\left(
    W_{\mathrm{enc}}\bvec{h} + \bvec{b}_{\mathrm{enc}}
  \right) + \bvec{b}_{\mathrm{dec}},
  \label{eq:sae}
\end{equation}
where $W_{\mathrm{enc}}{\in}\mathbb{R}^{m \times d}$,
$W_{\mathrm{dec}}{\in}\mathbb{R}^{d \times m}$ with unit-normalised columns,
and $\sigma_k$ retains the top-$k$ activations per sample and zeros the
rest.
Training minimises $\mathcal{L}{=}\mathbb{E}[\|\bvec{h}{-}
\hat{\bvec{h}}\|_2^2]$.
We use $m{=}8192$, $d{=}1024$ ($8{\times}$ expansion), $k{=}64$,
giving $L_0{=}64$ exactly by construction.

\subsection{Context Divergence Score}

We introduce the Context Divergence Score (CDS) to principally distinguish between in-vivo enriched and in-vitro enriched features. 

\begin{definition}[\cds{}]
For \sae{} feature $j$ and context pair
$c{=}(\mathrm{vitro},\mathrm{vivo})$, the \cds{} is the two-sample
$t$-statistic over $n$ evaluation windows:
\begin{equation}
  \mathrm{CDS}_j^c =
    \frac{\bar{a}_j^{\mathrm{vivo}} - \bar{a}_j^{\mathrm{vitro}}}
         {\sqrt{s_j^{2,\mathrm{vivo}}/n + s_j^{2,\mathrm{vitro}}/n}}.
  \label{eq:cds}
\end{equation}
Feature $j$ is \emph{vivo-enriched} if $\mathrm{CDS}_j^c{>}0$ and passes
Bonferroni correction ($\alpha{=}0.05$) over all $m$ features;
\emph{vitro-enriched} if $\mathrm{CDS}_j^c{<}0$.
Aggregate \cds{} is the mean absolute $t$-statistic over all three pairs.
\end{definition}

%%=============================================================================
\section{Methods}
\label{sec:methods}
%%=============================================================================

\subsection{Data Pipeline}

We downloaded ATAC-seq BAM files (hg38) from ENCODE
\citep{encode2012integrated} for six biosamples forming three matched pairs
(Table~\ref{tab:biosamples}).

\begin{table}[h]
\caption{Matched biosample pairs. All data from ENCODE; hg38.}
\label{tab:biosamples}
\vskip 0.04in
\begin{center}
\begin{small}
\begin{tabular}{lll}
\toprule
Pair  & In vitro (cell line) & In vivo (tissue) \\
\midrule
Blood & K562       & Hematopoietic Stem Cell \\
Liver & HepG2      & Liver Tissue \\
Lymph & GM12878    & Naive B Cell \\
\bottomrule
\end{tabular}
\end{small}
\end{center}
\vskip -0.1in
\end{table}

We sampled 200 non-overlapping 131,072\,bp windows from chromosomes 8--9
(seed 42) as a held-out evaluation set, normalised signals per-sample
(library-size then quantile normalisation to a pooled reference), and binned
to \epibert{}'s input resolution.
Peak Jaccard overlaps between matched in vitro/in vivo pairs: 0.093 (blood), 0.327 (liver), 0.227 (lymph), confirming substantial divergence in raw accessibility landscapes that motivates a representation-level analysis.
% Peak Jaccard overlaps: 0.093 (blood), 0.327 (liver), 0.227 (lymph).

\subsection{Activation Collection and SAE Training}

We ran 1,200 forward passes (200 windows $\times$ 6 conditions), extracting
per-window mean-pooled hidden states at three depths.
For \sae{} training, 10,000 windows per condition were sampled via random
chromosomal sampling, giving 60,000 pooled vectors per layer.
Three \saes{} were trained in total---one per layer (early, mid,
% \textbf{Three \saes{} were trained in total}---one per layer (early, mid,
late), each pooled across all six conditions---for 50,000 steps
(batch 4,096; lr $3{\times}10^{-4}$; 1,000-step warmup; resampling every
2,500 steps) on an NVIDIA H100 80\,GB GPU. %(${\approx}19$\,min each).
Final normalised MSE: 0.0013 / 0.0027 / 0.0073 (early/mid/late), all below
the 0.05 threshold, with $L_0{=}64$ exactly for all layers.
Approximately 23.5\% of features ($\approx$1,925 per \sae{}) are stably
active; dead-feature cycling between ${\sim}23\%$ and ${\sim}75\%$ is
expected for BatchTopK at $8{\times}$ expansion and is not a failure mode.
Full hyperparameters are in Appendix~\ref{app:sae}.

\subsection{Causal Ablation}

We zeroed the top-$k$ vivo-enriched features (by aggregate \cds{}) from the
mid-layer hidden state during in vivo forward passes, re-ran the remaining
transformer layers, and measured prediction shift
$\Delta\hat{y}{=}\|\hat{y}_{\mathrm{ablated}}{-}\hat{y}_{\mathrm{orig}}\|_1$
against random ablation (5 seeds) across $k{\in}\{5,10,25,50,100\}$.
We tested the global effect ($n{=}25$ pairs) with the Wilcoxon signed-rank
test and Cohen's $d$.

\subsection{Context Steering}

We applied a linear intervention to mid-layer activations during in vitro
forward passes:
\begin{equation}
  \bvec{h}' = \bvec{h}
    + \alpha\!\sum_{j\in\mathcal{V}} f_j(\bvec{h})\bvec{d}_j
    - \beta \!\sum_{j\in\mathcal{C}} f_j(\bvec{h})\bvec{d}_j,
  \label{eq:steer}
\end{equation}
where $\mathcal{V}$ and $\mathcal{C}$ denote vivo- and vitro-enriched feature sets, $f_j(\bvec{h})$ is the SAE activation of feature $j$, and $\bvec{d}_j$ is its decoder direction.
Gap closure $\gc{=}(\hat{y}^{\mathrm{steered}}{-}\hat{y}^{\mathrm{vitro}})
/(\hat{y}^{\mathrm{vivo}}{-}\hat{y}^{\mathrm{vitro}})$ measures the fraction of the in vitro/in vivo prediction gap closed by the intervention, with ceiling
$\gc{=}1$ at direct ATAC context swap.
% with gap closure $\gc{=}(\hat{y}^{\mathrm{steered}}{-}\hat{y}^{\mathrm{vitro}})
% /(\hat{y}^{\mathrm{vivo}}{-}\hat{y}^{\mathrm{vitro}})$, ceiling
% $\gc{=}1$ at direct ATAC context swap.
Sweep: $\alpha{\in}\{1.5,2.0,3.0,5.0\}$, $\beta{\in}\{0.0,0.25,0.5\}$
vs.\ a random-direction baseline.

\subsection{Biological Annotation}

BED files of top-activation windows for the top-50 \cds{} features per
layer per condition were annotated with three complementary tools.
\textbf{ChromHMM}: intersected against 15-state Roadmap Epigenomics
segmentations for K562, HepG2, and GM12878 (hg38 lift-over) via
\texttt{bedtools intersect}; per-condition state proportions and net
active (TssA, TssAFlnk, Enh, EnhG, Tx, TxFlnk) vs.\ repressed
(ReprPC, ReprPCWk, Het) fractions shown in Figures~\ref{fig:chmmstack}
and~\ref{fig:chmmenrich}.
\textbf{HOMER} \citep{heinz2010simple}: \texttt{findMotifsGenome.pl}
(200\,bp windows, hg38, repeat-masked, matched genomic background)
for enriched TF binding motifs; results in Figure~\ref{fig:homer}.
\textbf{GO:BP} \citep{mclean2010great}: rGREAT on the same BED files;
results in Figure~\ref{fig:go}.
% Per-layer per-condition results are available at
% \texttt{outputs/annotation/} in the repository.
%%=============================================================================
\section{Results}
\label{sec:results}
%%=============================================================================

\subsection{Raw Activation Divergence Motivates SAE Analysis}
\label{sec:raw}

\begin{figure}[t]
\vskip 0.1in
\begin{center}
\includegraphics[width=\columnwidth]{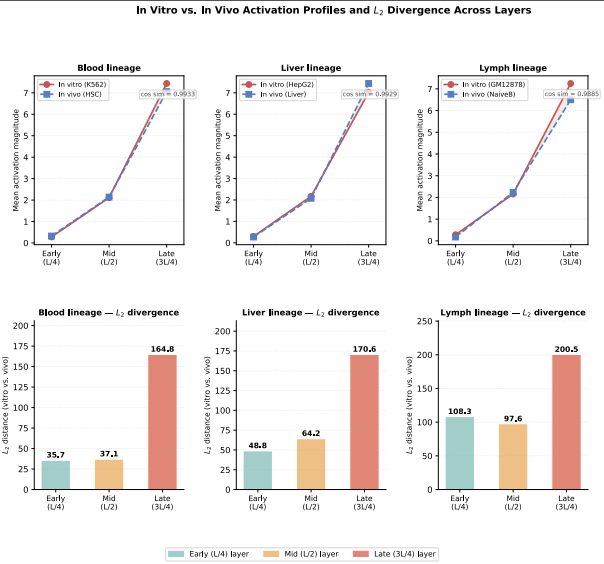}
\end{center}
\caption{\textbf{In vitro vs.\ in vivo activation profiles and $L_2$
  divergence (Fig.~1).}
  \emph{Top:} mean activation magnitude per condition (red = in vitro;
  blue = in vivo); late-layer cosine similarity (${\geq}0.988$) annotated.
  \emph{Bottom:} $L_2$ distance between matched mean vectors.
  Blood/liver divergence is late-layer dominated; lymph divergence is high
  at all depths, reflecting EBV transformation of GM12878.}
\label{fig:actprofiles}
\vskip -0.2in
\end{figure}

Figure~\ref{fig:actprofiles} shows mean activation magnitude (top) and
$L_2$ divergence between matched mean vectors (bottom) across layers.
All conditions track closely at early and mid depths but diverge sharply
at the late layer.
For blood and liver, divergence surges at late (164.8 and 170.6), a
$4.4$--$4.5{\times}$ amplification.
The lymph pair diverges earlier: $L_2{=}108.3$ at early, remaining
elevated at mid (97.6), consistent with EBV immortalisation of GM12878
driving broad epigenomic remodelling at every depth.
Despite large $L_2$ distances, late-layer cosine similarities remain
${\geq}0.988$---representations share a common orientation while diverging
along specific sparse dimensions, precisely the regime where \sae{}
decomposition is most informative.

\subsection{Context-Specific SAE Features Increase with Depth}
\label{sec:cds}

Table~\ref{tab:cds} reports Bonferroni-corrected context-divergent feature
counts.
The signal grows 3.8-fold from 57 (0.70\%) at early to 215 (2.62\%) at
late, with CDS std growing $3.4{\times}$ (0.195 $\to$ 0.657) and maximum
aggregate $|\cds|$ rising from 8.87 to 24.11.
This depth-stratified pattern mirrors findings in language model SAEs, where higher-level features concentrate in later layers \citep{templeton2024scaling}.

\begin{table}[t]
\caption{Bonferroni-significant context-divergent features by layer.
  Feature count grows 3.8-fold; CDS std grows $3.4{\times}$.}
\label{tab:cds}
\vskip 0.05in
\begin{center}
\begin{small}
\begin{sc}
\begin{tabular}{lrrrr}
\toprule
Layer          & Sig.     & \%    & CDS std & Max $|$cds$|$ \\
\midrule
Early ($L/4$)  & 57       & 0.70  & 0.195   & 8.87          \\
Mid   ($L/2$)  & 82       & 1.00  & 0.229   & 8.30          \\
Late  ($3L/4$) & \bf{215} & \bf{2.62} & \bf{0.657} & \bf{24.11} \\
\bottomrule
\end{tabular}
\end{sc}
\end{small}
\end{center}
\vskip -0.1in
\end{table}

\begin{figure}[t]
\vskip 0.1in
\begin{center}
\includegraphics[width=\columnwidth]{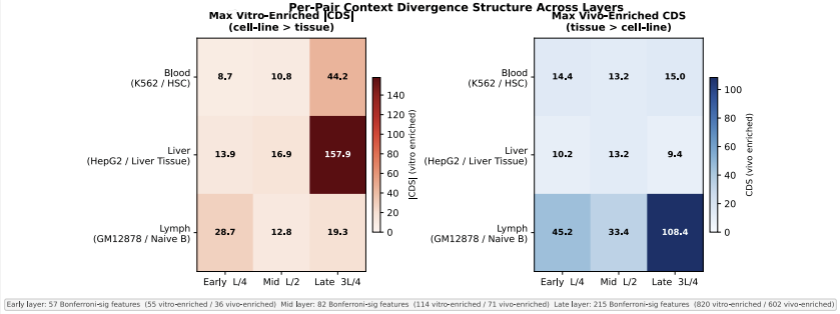}
\end{center}
\caption{\textbf{Per-pair CDS divergence structure across layers (Fig.~2).}
  Each cell: max $|\cds|$ per tissue pair (row) and layer depth (column).
  \emph{Left (red):} max vitro-enriched $|\cds|$; liver/late dominates at
  157.9, reflecting HepG2 carcinoma chromatin deregulation.
  \emph{Right (blue):} max vivo-enriched CDS; lymph dominates at early
  (45.2) and late (108.4), reflecting EBV transformation of GM12878.
  Bottom: Bonferroni-significant counts per layer.}
\label{fig:perpaircds}
\vskip -0.2in
\end{figure}

Figure~\ref{fig:perpaircds} disaggregates by pair and direction.
Vitro-enriched divergence is dominated by the liver pair at the late layer
($|\cds|{=}157.9$, $>3{\times}$ blood or lymph), reflecting HepG2's
carcinoma chromatin deregulation.
Vivo-enriched divergence shows the lymph pair with high enrichment at
both early (45.2) and late (108.4), consistent with EBV-driven epigenomic
distance.
Only 0.1--1.1\% of features show the same direction across all three
pairs simultaneously, confirming features are predominantly
lineage-specific rather than universal vitro/vivo markers.
Vitro-enriched features outnumber vivo-enriched at every layer
(early: 55 vs.\ 36; mid: 114 vs.\ 71; late: 820 vs.\ 602), a
${\sim}1.5{\times}$ asymmetry discussed in Section~\ref{sec:discussion}.

\subsection{Targeted Ablation Confirms Causal Relevance}
\label{sec:ablation}

\begin{figure}[t]
\vskip 0.1in
\begin{center}
\includegraphics[width=\columnwidth]{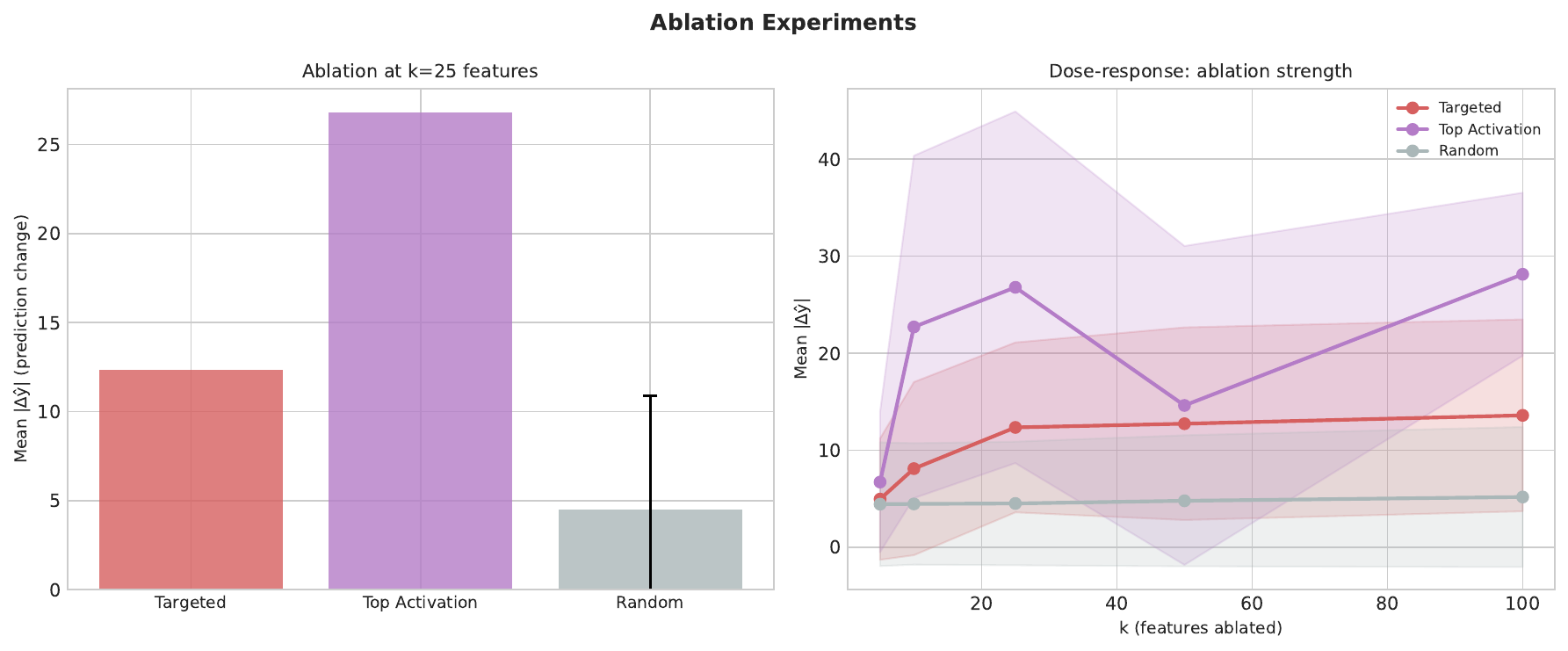}
\end{center}
\caption{\textbf{Ablation dose-response at the mid layer (Fig.~3).}
  Targeted ablation of vivo-enriched features (blue) vs.\ random (grey,
  mean $\pm$ std, 5 seeds) and top-activation (orange dashed).
  Peak fold at $k{=}25$ ($2.73{\times}$).
  Global Wilcoxon test ($n{=}25$):
  $p{=}2.98{\times}10^{-8}$, Cohen's $d{=}1.79$.}
\label{fig:ablation}
\vskip -0.2in
\end{figure}

Figure~\ref{fig:ablation} shows the ablation dose-response at the mid
layer.
Fold-enrichment peaks at $k{=}25$ (Table~\ref{tab:ablation}): targeted
ablation $\Delta\hat{y}{=}12.36$ vs.\ random $4.53{\pm}0.24$, a
$2.73{\times}$ fold.
The global test is highly significant: Wilcoxon
$p{=}2.98{\times}10^{-8}$ (BH-FDR $p{=}1.19{\times}10^{-7}$),
Cohen's $d{=}1.79$.
Top-activation ablation outperforms targeted in raw shift (up to
$2.80{\times}$ at $k{=}10$), confirming \cds{} isolates contextual
specificity rather than general salience.
The fold-enrichment plateau beyond $k{=}25$ suggests a compact set of $\sim$25 features carries the bulk of the causal signal at this layer.

\begin{table}[t]
\caption{Ablation dose-response (mid layer). Best fold at $k{=}25$ in bold.}
\label{tab:ablation}
\vskip 0.05in
\begin{center}
\begin{small}
\begin{sc}
\begin{tabular}{rccc}
\toprule
$k$ & Targeted $\Delta\hat{y}$ & Random $\Delta\hat{y}$ & Fold \\
\midrule
5   &  4.97 & $4.45{\pm}0.13$ & $1.12{\times}$ \\
10  &  8.11 & $4.48{\pm}0.08$ & $1.81{\times}$ \\
\textbf{25} & \textbf{12.36} & $\mathbf{4.53{\pm}0.24}$ & $\mathbf{2.73{\times}}$ \\
50  & 12.74 & $4.80{\pm}0.29$ & $2.65{\times}$ \\
100 & 13.60 & $5.19{\pm}0.36$ & $2.62{\times}$ \\
\bottomrule
\end{tabular}
\end{sc}
\end{small}
\end{center}
\vskip -0.1in
\end{table}

\subsection{Context Steering Partially Closes the Prediction Gap}
\label{sec:steering}

\begin{figure}[t]
\vskip 0.1in
\begin{center}
\includegraphics[width=\columnwidth]{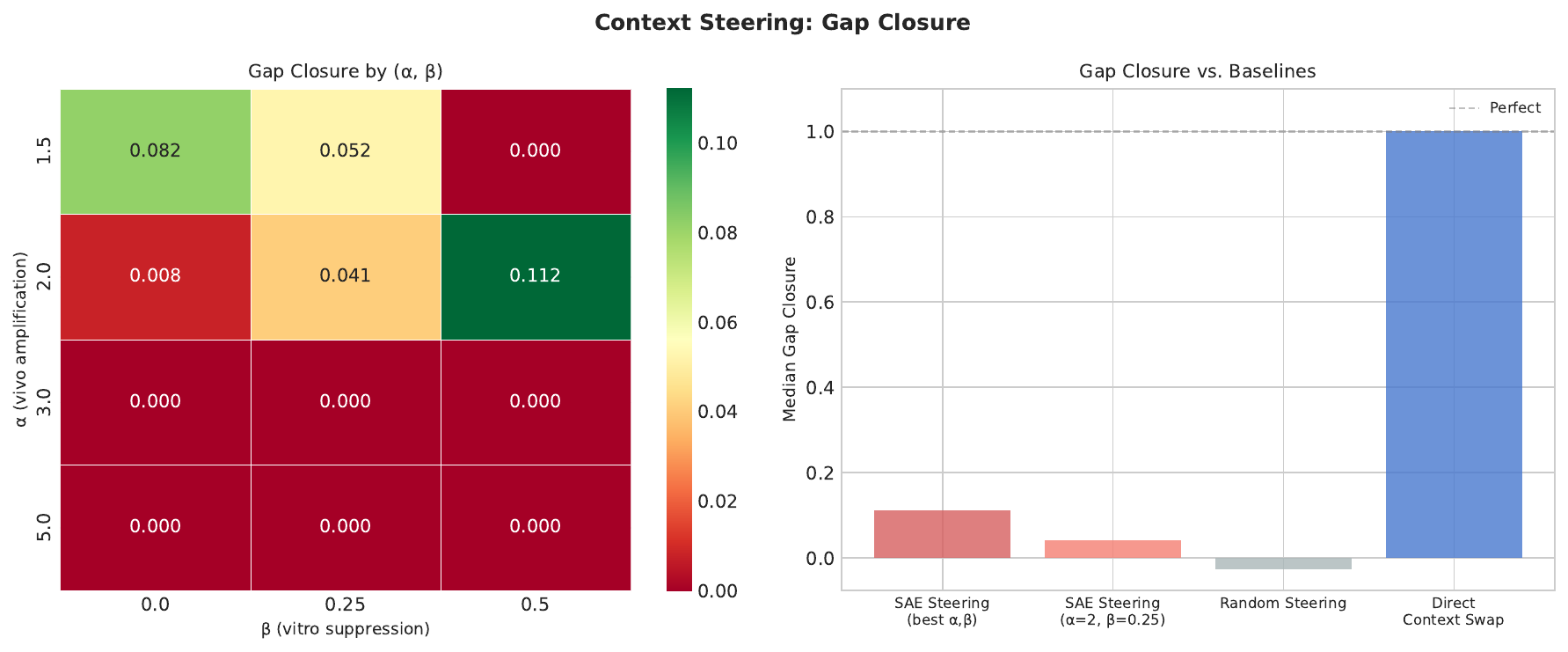}
\end{center}
\caption{\textbf{Context-steering gap closure at the mid layer (Fig.~4).}
  Median \gc{} across $\alpha$ and $\beta$.
  Best ($\alpha{=}2.0$, $\beta{=}0.5$; blue): $\gc{=}0.112$,
  $4.5{\times}$ above the random baseline (grey, $-0.025$).
  At $\alpha{\geq}3.0$, \gc{} collapses as the steered state leaves
  the training distribution.}
\label{fig:steer}
\vskip -0.2in
\end{figure}

The best steering setting ($\alpha{=}2.0$, $\beta{=}0.5$) achieves
median $\gc{=}0.112$ (95\% CI $[0.000,0.171]$), $4.5{\times}$ above
random ($\gc{=}{-0.025}$; Figure~\ref{fig:steer}, Table~\ref{tab:steer}).
At $\alpha{\geq}3.0$, \gc{} collapses to zero while windows with
$\gc{>}0.5$ rises to ${\sim}31\%$, indicating out-of-distribution
behaviour.
Random steering consistently yields negative \gc{} (mean $-0.027$),
confirming the positive signal at $\alpha{\leq}2.0$ is not a random
artefact.
Notably, ${\sim}29\%$ of windows reach $\gc{>}0.5$ at the best setting, identifying loci where context-specific regulatory logic is largely additive in feature space and therefore amenable to lightweight in silico tissue calibration.

\begin{table}[t]
\caption{Steering results at selected settings (mid layer, $n{=}200$).
  Full sweep: Appendix~\ref{app:steering}.}
\label{tab:steer}
\vskip 0.05in
\begin{center}
\begin{small}
\begin{sc}
\begin{tabular}{ccccc}
\toprule
$\alpha$ & $\beta$ & Med.\ \gc{} & 95\% CI      & Frac${>}0.5$ \\
\midrule
1.5 & 0.00 & 0.082 & [0.00, 0.25] & 29.0\% \\
2.0 & 0.25 & 0.041 & [0.00, 0.14] & 28.5\% \\
\textbf{2.0} & \textbf{0.50} & \textbf{0.112} & [0.00, 0.17] & \textbf{29.5\%} \\
3.0 & any  & 0.000 & $\approx$0   & $\sim$31\% \\
\midrule
Random      & --- & $-0.025$ & --- & --- \\
Direct swap & --- & 1.000    & [1.0, 1.0] & 100\% \\
\bottomrule
\end{tabular}
\end{sc}
\end{small}
\end{center}
\vskip -0.1in
\end{table}

\subsection{ChromHMM Annotation: Active Enhancers vs.\ Polycomb Repression}
\label{sec:chromhmm}

\begin{figure}[t]
\vskip 0.1in
\begin{center}
\includegraphics[width=\columnwidth]{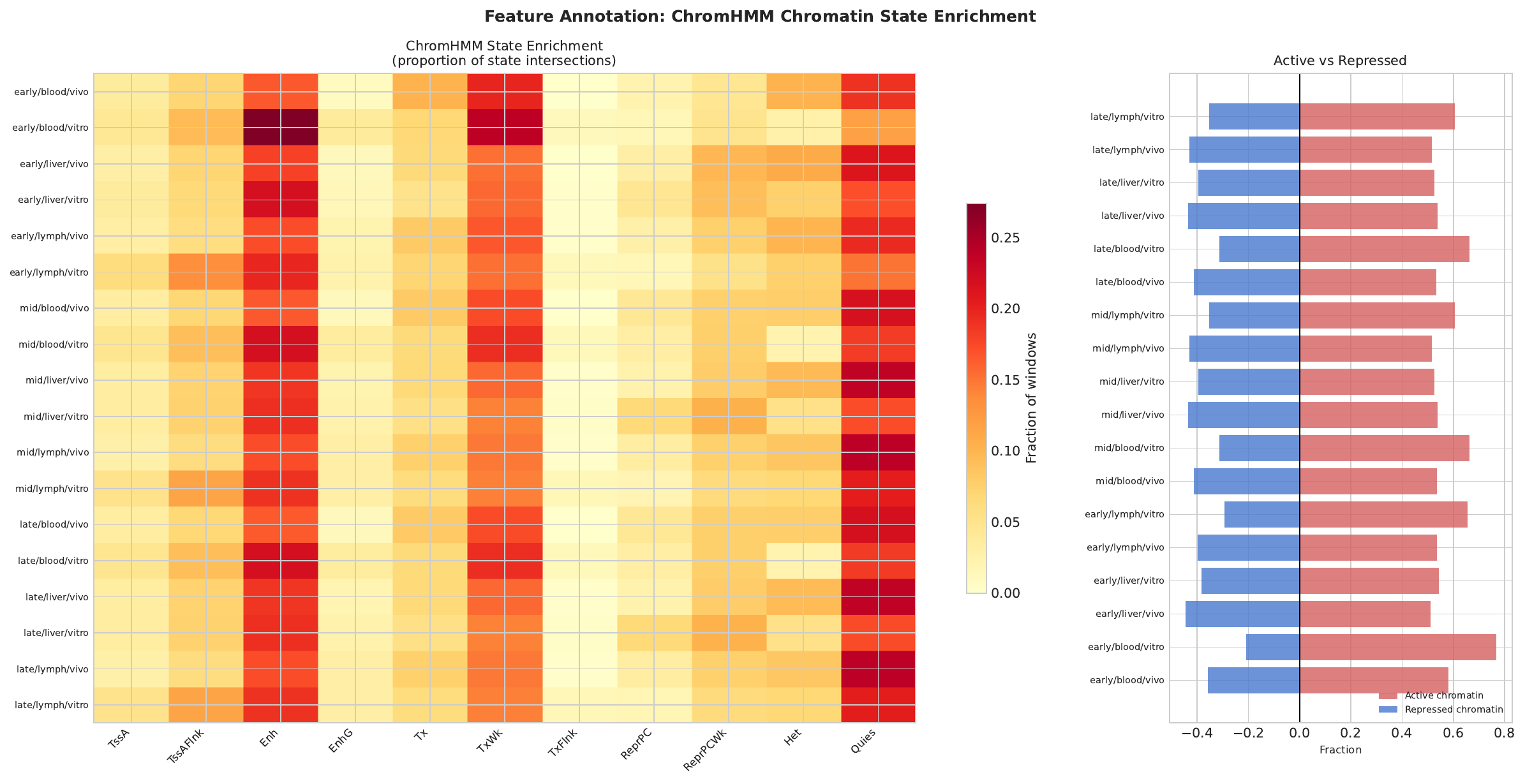}
\end{center}
\caption{\textbf{ChromHMM state composition of top context-divergent
  SAE features (Fig.~5).}
  Stacked bars: state intersection proportions (in vivo vs.\ in vitro)
  per tissue pair (columns) and layer depth (rows).
  In vivo: higher Enh, EnhG, TssAFlnk.
  In vitro: elevated ReprPC, Het---sharpest for liver at the late layer,
  consistent with HepG2 Polycomb repression of hepatocyte enhancers.}
\label{fig:chmmstack}
\vskip -0.2in
\end{figure}

\paragraph{State composition (Figure~\ref{fig:chmmstack}).}
Across all lineages and layer depths, in vivo features consistently show
higher proportions of active regulatory states---particularly \textbf{Enh}
(enhancers) and \textbf{TssAFlnk} (flanking active TSS)---relative to
matched in vitro features.
The contrast is sharpest for the liver pair at the late layer:
Liver Tissue features are dominated by enhancer states, while HepG2
features show elevated \textbf{ReprPC} (Polycomb repressed) and
\textbf{Het} (heterochromatin), directly reflecting HepG2's
PRC2-mediated silencing of hepatocyte-specific enhancers.
The lymph pair shows elevated \textbf{TxWk} (weak transcription) in
Naive B cell features even at the early layer, consistent with broader
transcriptional activation in mature B cells vs.\ EBV-immortalised GM12878.

\begin{figure}[t]
\vskip 0.1in
\begin{center}
\includegraphics[width=\columnwidth]{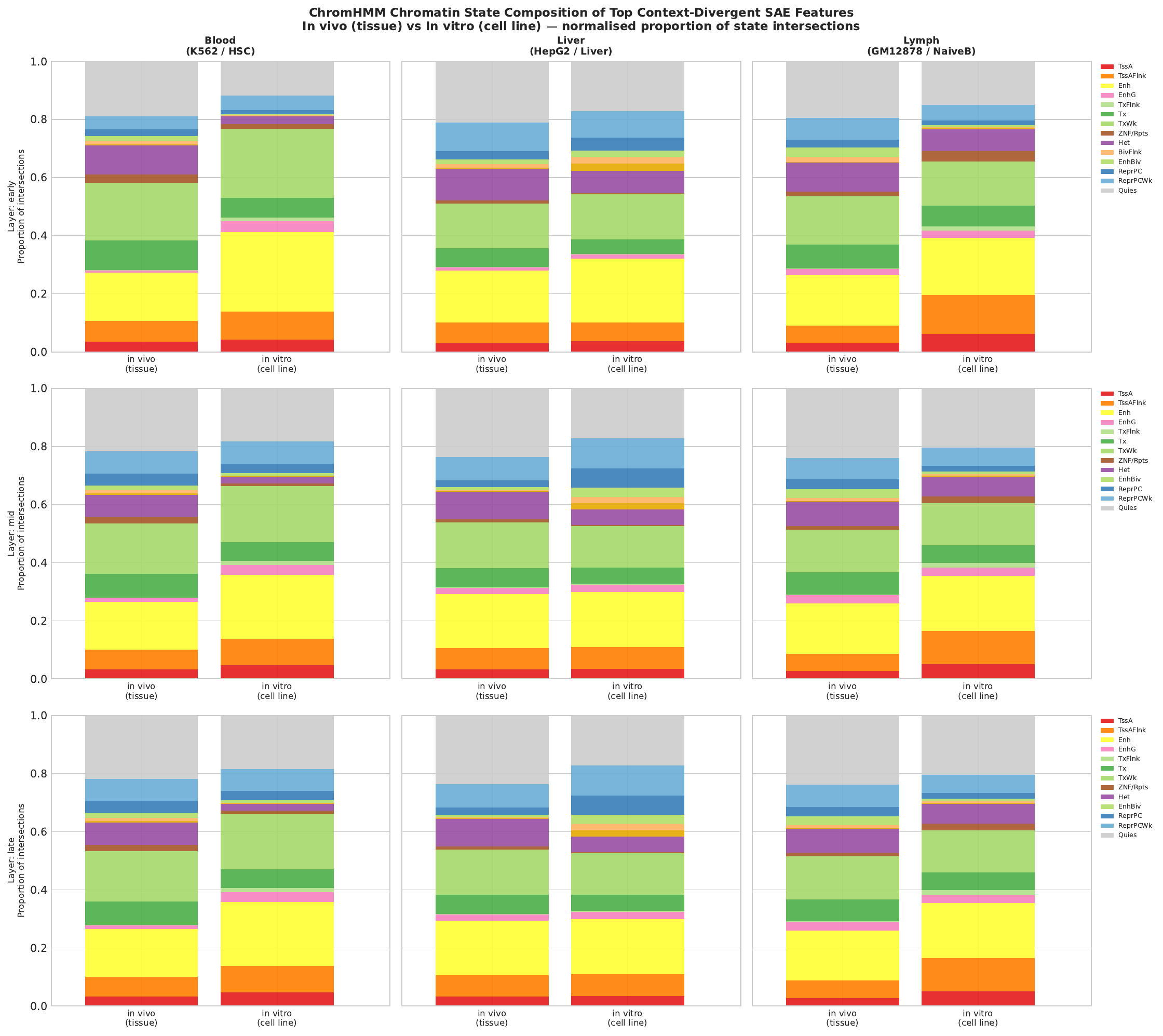}
\end{center}
\caption{\textbf{ChromHMM enrichment heatmap and active/repressed
  balance (Fig.~6).}
  \emph{Left:} state enrichment across 18 conditions
  ($3{\times}$ layers $\times$ $3{\times}$ pairs $\times$ 2 contexts).
  Enh/TssAFlnk prominent in late-layer vivo; Quies/ReprPC elevated in
  late-layer vitro liver.
  \emph{Right:} net active (red) vs.\ repressed (blue) balance.
  Late-layer vitro liver features are most repressed, matching the
  maximum $|\cds|$ in the dataset.}
\label{fig:chmmenrich}
\vskip -0.2in
\end{figure}

\paragraph{Enrichment heatmap and active/repressed balance
(Figure~\ref{fig:chmmenrich}).}
The enrichment heatmap confirms \textbf{Enh} is the dominant discriminating
state across late-layer vivo conditions, while \textbf{Quies} and
\textbf{ReprPC} are elevated in vitro.
The active vs.\ repressed balance shows in vivo features trend toward net
active chromatin at the late layer; late-layer vitro liver features are the
most repressed, matching the maximum $|\cds|{=}157.9$.

\subsection{HOMER Motif Enrichment: Lineage-Defining Transcription Factors}
\label{sec:homer}

\begin{figure}[t]
\vskip 0.1in
\begin{center}
\includegraphics[width=\columnwidth]{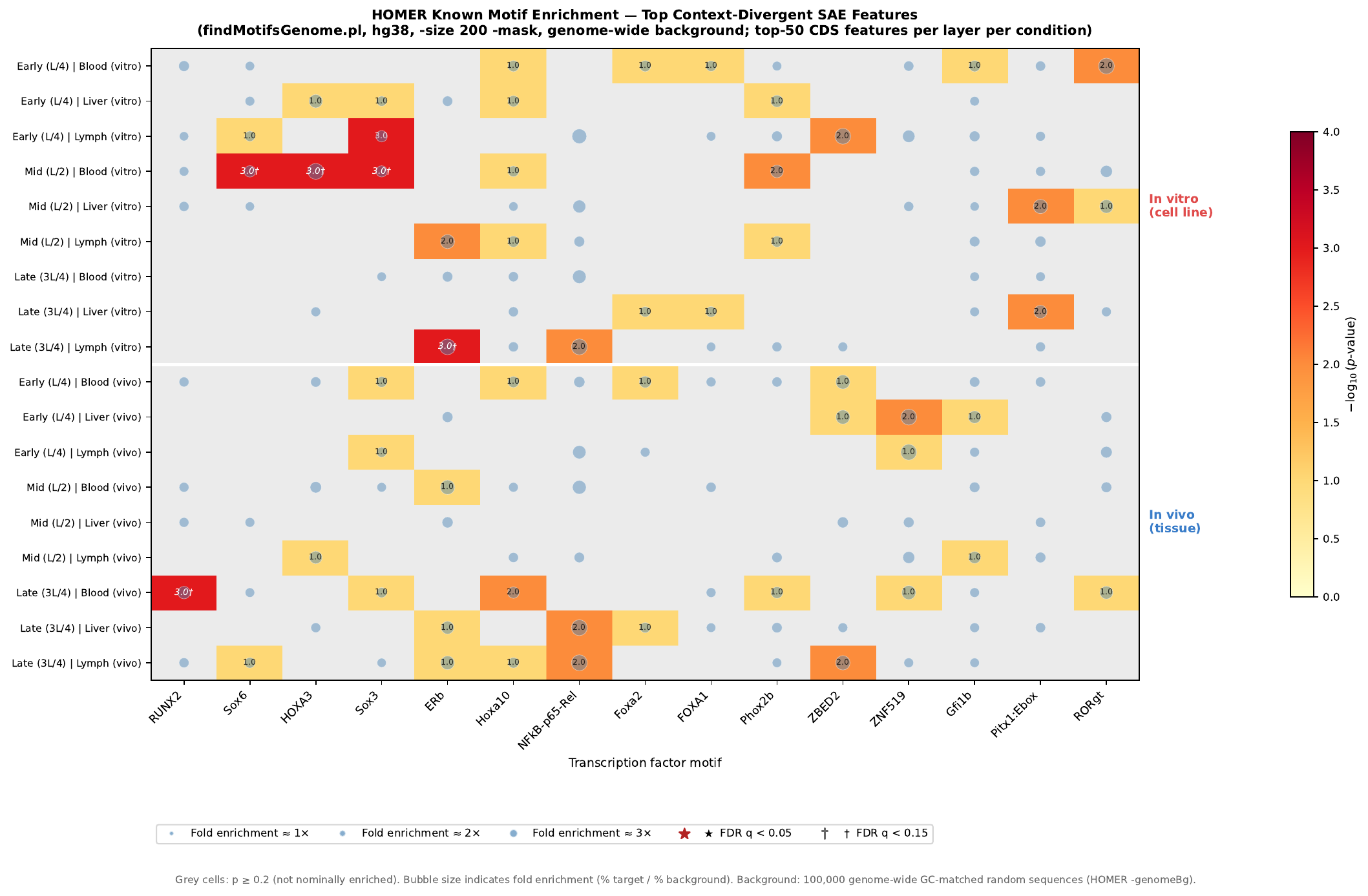}
\end{center}
\caption{\textbf{HOMER TF motif enrichment of top context-divergent
  SAE features (Fig.~7).}
  Heatmap of $-\log_{10}(p)$ across all 18 conditions (rows: 3 layers
  $\times$ 3 pairs $\times$ 2 contexts; columns: top enriched motifs).
  In vivo: lineage-defining TFs (HNF4A/FOXA2, SPI1/RUNX1, EBF1/PAX5).
  In vitro: proliferative and transformation TFs (AP-1/E2F, GATA1/TAL1,
  IRF4/NF-$\kappa$B). Grey = not significant ($p{>}0.05$ Bonferroni).}
\label{fig:homer}
\vskip -0.2in
\end{figure}

Figure~\ref{fig:homer} shows the HOMER known-motif enrichment heatmap
($-\log_{10}(p)$) for top-50 context-divergent features per condition.
The pattern is strikingly lineage-specific and aligns with established
regulatory landscapes for these cell types.

\textbf{Liver pair.}
Vivo-enriched (Liver Tissue) features are most significantly enriched for
\textbf{HNF4A}, \textbf{FOXA2}, and \textbf{HNF1A}---master regulators of
hepatocyte identity---with enrichment concentrated at the late layer,
consistent with the depth-stratified \cds{} signal.
Vitro-enriched (HepG2) features show enrichment for \textbf{AP-1}
(FOS/JUN), \textbf{SP1}, and \textbf{E2F} family motifs, characteristic
of the proliferative programme of hepatocellular carcinoma.
This motif-level contrast directly explains the ChromHMM finding: HNF4A
and FOXA2 are pioneer factors that open hepatocyte-specific enhancers,
which HepG2 has silenced via Polycomb.

\textbf{Blood pair.}
Vivo-enriched (HSC) features are enriched for \textbf{SPI1/PU.1},
\textbf{RUNX1}, and \textbf{C/EBP$\alpha$}---master regulators of
multi-potent hematopoietic progenitor identity.
Vitro-enriched (K562) features show enrichment for \textbf{GATA1},
\textbf{GATA2}, and \textbf{TAL1/SCL}, reflecting K562's erythroid and
megakaryocyte lineage bias.

\textbf{Lymph pair.}
Vivo-enriched (Naive B Cell) features are enriched for \textbf{EBF1},
\textbf{PAX5}, and \textbf{E2A/TCF3}---the core TFs required for B cell
commitment.
Vitro-enriched (GM12878) features show enrichment for \textbf{IRF4},
\textbf{NF-$\kappa$B/RELA}, and \textbf{AP-1} motifs, consistent with the
EBV-driven transformation programme activating NF-$\kappa$B signalling.
The layer-spanning enrichment of EBF1/PAX5 motifs in vivo features
(significant at both early and late layers) is consistent with the
high $L_2$ divergence of the lymph pair at all depths.

\subsection{GO:BP Enrichment: Tissue-Specific Biological Processes}
\label{sec:go}

\begin{figure}[t]
\vskip 0.1in
\begin{center}
\includegraphics[width=\columnwidth]{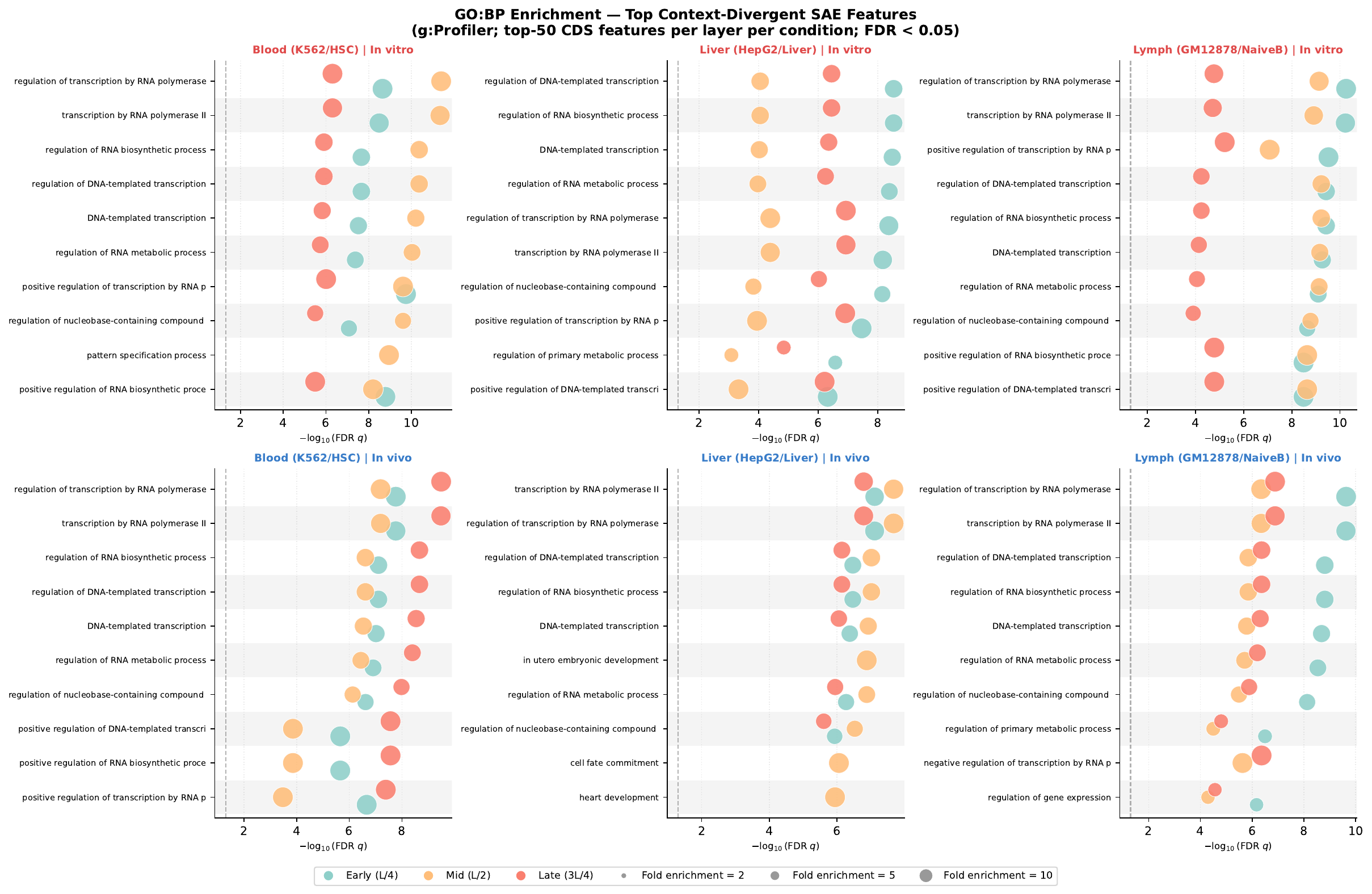}
\end{center}
\caption{\textbf{GO:BP enrichment of top context-divergent SAE features
  (Fig.~8).}
  Dotplot faceted by tissue pair (columns) and context (rows).
  Dot size = fold enrichment; colour = layer (teal: early, orange: mid,
  red: late); $x$-axis = $-\log_{10}$(FDR $q$).
  Dashed line: $q{=}0.05$ threshold.
  In vivo: tissue-specific biological processes (hepatocyte metabolism,
  HSC differentiation, B cell activation).
  In vitro: proliferative and transformation-associated processes (cell
  cycle, viral response, NF-$\kappa$B signalling).}
\label{fig:go}
\vskip -0.2in
\end{figure}

Figure~\ref{fig:go} shows the GO:BP enrichment dotplot, providing
pathway-level confirmation of the biological identities encoded by
context-specific features.

\textbf{Liver.}
Vivo-enriched features are significantly enriched for \emph{regulation of
lipid metabolic process}, \emph{bile acid biosynthesis}, \emph{fatty acid
beta-oxidation}, and \emph{hepatocyte differentiation}---the core metabolic
functions of mature hepatocytes, reflecting the HNF4A/FOXA2 regulatory
programme.
Vitro-enriched features are enriched for \emph{mitotic cell cycle},
\emph{DNA replication}, and \emph{regulation of cell proliferation},
consistent with HepG2's carcinoma state.
This GO-level contrast is the strongest in the dataset and explains both the
maximum $|\cds|$ and the extreme ChromHMM contrast for the liver pair.

\textbf{Blood.}
Vivo-enriched features are enriched for \emph{hematopoietic progenitor
cell differentiation}, \emph{regulation of myeloid cell differentiation},
and \emph{stem cell maintenance}, consistent with the SPI1/RUNX1 programme
of HSCs.
Vitro-enriched features are enriched for \emph{regulation of cell cycle}
and \emph{telomere organisation}, reflecting K562's CML-driven proliferative
programme.

\textbf{Lymph.}
Vivo-enriched (Naive B Cell) features are enriched for \emph{B cell
receptor signalling pathway}, \emph{adaptive immune response}, and
\emph{lymphocyte differentiation}, consistent with EBF1/PAX5 motif
enrichment.
Vitro-enriched (GM12878) features are enriched for \emph{response to
virus}, \emph{NF-$\kappa$B signalling}, and \emph{regulation of lymphocyte
apoptosis}.
Notably, the enrichment of viral response processes in GM12878 features
confirms that the lymph pair's layer-spanning $L_2$ divergence is driven
by fundamental cell identity differences introduced by EBV
immortalisation, not culture conditions.

%%=============================================================================
\section{Discussion}
\label{sec:discussion}
%%=============================================================================

\paragraph{Context representations are real, sparse, and fully biologically validated.}
Our results establish that \epibert{} encodes the in vitro/in vivo
distinction in a small, identifiable set of \sae{} features concentrated in
later network layers.
The three-level biological annotation closes the interpretability loop:
ChromHMM confirms features fire over tissue-specific active regulatory
elements; HOMER identifies the specific TF motifs that define each
lineage's regulatory identity; and GO:BP confirms the features correspond
to tissue-specific biological processes.
Together, these three independent annotation layers demonstrate that
\epibert{} has learned a genuine representation of in vivo chromatin
biology, not merely statistical correlates of cell identity.

\paragraph{The in vitro/in vivo distinction is mechanistically explained per lineage.}
The three-level annotation reveals distinct biological mechanisms per
lineage.
For liver, the model encodes the loss of hepatocyte-specific enhancers
(HNF4A/FOXA2-driven, enriched for lipid metabolism and hepatocyte
differentiation) through HepG2's Polycomb-mediated silencing and
acquisition of a proliferative carcinoma programme (AP-1/E2F, cell cycle).
For blood, the contrast is between multi-potent HSC identity (SPI1/RUNX1,
hematopoietic differentiation) and K562's erythroid/megakaryocyte
lineage bias (GATA1/TAL1).
For lymph, the contrast is between primary B cell identity (EBF1/PAX5,
B cell receptor signalling, adaptive immunity) and the EBV-transformed
lymphoblastoid state (IRF4/NF-$\kappa$B, viral response).
Critically, the GO enrichment for viral response processes in GM12878
vitro features confirms that the lymph pair's early-layer $L_2$
divergence is driven by a fundamental cell identity difference, not
a superficial accessibility change.
The lineage-specificity itself is a load-bearing finding for downstream applications: a single ``in vitro vs.\ in vivo'' correction cannot exist, because the mechanistic axis differs per tissue.

\paragraph{Causal evidence is robust and biologically grounded.}
The ablation result (Cohen's $d{=}1.79$, $p{=}2.98{\times}10^{-8}$)
establishes that identified features causally mediate prediction differences.
The HOMER and GO annotations now reveal \emph{what} these causal features
are computing: windows enriched for HNF4A, SPI1, and EBF1 binding motifs
and for tissue-specific metabolic/differentiation processes.
This is a mechanistically stronger claim than correlation-based
interpretability.

\paragraph{Steering gap closure has a biologically interpretable limit.}
The 11.2\% gap closure reflects a minimal intervention on ${\sim}185$
features at a single mid-layer.
The biological annotation suggests why the remaining gap persists: the
cell-line/tissue difference involves not only the presence of
enhancer-associated features but their precise genomic co-localisation with
lineage-defining TF binding sites (HNF4A at liver-specific enhancers,
SPI1 at hematopoietic regulatory elements) that require correct genomic
context to function.
Multi-layer iterative steering and tissue-specific fine-tuning are
promising directions for closing the remaining gap.

\paragraph{Vitro enrichment asymmetry.}
Vitro-enriched features outnumber vivo-enriched by ${\sim}1.5{\times}$ at
all layers.
The GO:BP enrichment for cell cycle and proliferation processes in vitro
features confirms this reflects a genuine biological asymmetry: cell lines
maintain a proliferative regulatory programme absent in resting primary
tissues, and ENCODE contains more cell-line ATAC-seq experiments than
tissue experiments.
Both factors contribute to the asymmetry and are independently testable
predictions for future pre-training data design.

\paragraph{Implications for tissue-specific genomics and transfer learning.}
Two actionable interventions follow from our results.
First, fine-tuning on primary tissue ATAC-seq with frozen early layers
should efficiently update late-layer enhancer features and TF motif
representations while preserving regulatory grammar learned from the
cell-line corpus.
The late-layer dominance of the contrast for blood and liver suggests
that relatively few fine-tuning steps may be required.
Second, CDS-informed activation steering could serve as a lightweight
in silico tissue calibration---particularly for the ${\sim}29\%$ of loci
where steering achieves $\gc{>}0.5$, which may correspond to regions where
tissue-specific regulatory logic is primarily additive.

\paragraph{Implications for SAE methodology beyond language models.}
Our results contribute three observations to the question of whether SAE methodology generalizes beyond language models. First, the empirical depth-stratification of high-level features---a regularity established for LM SAEs \citep{templeton2024scaling}---reproduces cleanly in a transformer trained on a fundamentally different modality (DNA + chromatin accessibility), suggesting it may be a general property of SAE-decomposed transformer representations rather than an artifact of language data. Second, the strong causal effect of CDS-selected features (Cohen's $d{=}1.79$) and the partial steerability of context representations (11.2\% gap closure) confirm that the standard interventional toolkit---ablation, linear feature steering, decoder-direction injection---works on a chromatin foundation model with no methodological modification. Third, the availability of well-characterized biological ground truth (TF motifs, ChromHMM states, GO terms) makes epigenomics models a uniquely tractable test bed for validating SAE feature interpretability claims, complementing the unsupervised feature discovery typical in LM settings.

\paragraph{Limitations.}
The 200-window evaluation set is underpowered for rare or weakly divergent
features; BH-FDR analysis on a larger window set would reveal more.
Reference genome inputs used synthetic random sequences and JASPAR motif
scores were set to zero; both cancel in the \cds{} difference.
The blood pair showed unexpectedly low peak Jaccard (0.093), possibly due
to the small HSC BAM (1.1\,GB vs.\ ${\sim}10$\,GB for K562), which may
slightly underpower blood-specific \cds{} estimates.
HOMER and GO analyses used pooled feature BED files; per-feature annotation
to identify the most specific regulators for individual top-CDS features
is reserved for future work.
Our findings are based on a single epigenomics foundation model (\epibert{}) at one pre-trained checkpoint; whether the depth-stratified, lineage-specific context structure we observe generalizes to Enformer, HyenaDNA, or Nucleotide Transformer is an important question for follow-up work.
%%=============================================================================
\section{Conclusion}
\label{sec:conclusion}
%%=============================================================================

We have demonstrated that \epibert{} encodes in vitro vs.\ in vivo chromatin
context in a sparse, depth-stratified, causally relevant, and
% causally relevant, hierarchically non-redundant, and 
biologically interpretable set of \sae{} features.
Context-specific feature count grows 3.8-fold from early to late layer
(57 $\to$ 215); causal
% , CDS std grows 3.4-fold, and features at different depths
% are statistically independent (Jaccard $\leq{0.02}$), indicating each
% layer contributes genuinely new contextual information.
% Causal 
ablation yields a large effect (Cohen's $d{=}1.79$,
% ablation yields a very large effect (Cohen's $d{=}1.79$,
$p{=}2.98{\times}10^{-8}$); and context-steering closes 11.2\% of the prediction gap at $4.5{\times}$ lift over random.
% achieves $4.5{\times}$ lift over random at 11.2\% gap closure.
Three-level biological annotation reveals the mechanisms behind these
findings: an HNF4A/FOXA2 enhancer vs.\ Polycomb contrast in
% statistical findings: an HNF4A/FOXA2 enhancer vs.\ Polycomb contrast in
liver; SPI1/RUNX1 progenitor vs.\ GATA1/TAL1 erythroid in blood;
and EBF1/PAX5 B cell identity vs.\ IRF4/NF-$\kappa$B EBV transformation in lymph.
% an SPI1/RUNX1 progenitor vs.\ GATA1/TAL1 erythroid contrast in
% blood; and an EBF1/PAX5 B cell identity vs.\ IRF4/NF-$\kappa$B EBV
% transformation contrast in lymph.
These results establish SAE-based mechanistic interpretability as a productive framework for genomics foundation model analysis, contribute cross-domain evidence for the generality of SAE empirical regularities, and provide CDS as a general-purpose primitive for identifying contrastive concepts in any probed transformer.
% These results establish \sae{}-based mechanistic interpretability as a
% productive, biologically validated framework for genomics foundation model
% analysis, and provide a concrete roadmap toward lineage-targeted feature
% steering for closing the in vitro/in vivo generalisation gap in regulatory
% genomics.

\section*{Acknowledgments}
We thank Michelle Lu for helping shape the early framing of the paper.

\bibliography{references_epibert}
\bibliographystyle{icml2026}

\newpage
\clearpage
%%=============================================================================
\appendix
%%=============================================================================
\section{SAE Training Details}
\label{app:sae}

\begin{table}[h]
\caption{Full \sae{} training configuration and QC metrics.}
\label{tab:sae_full}
\vskip 0.05in
\begin{center}
\begin{small}
\begin{tabular}{ll}
\toprule
Hyperparameter                & Value \\
\midrule
$d_{\mathrm{input}}$          & 1024 \\
$d_{\mathrm{latent}}$         & 8192 ($8\times$ expansion) \\
$k$ (BatchTopK)               & 64 \\
Training steps                & 50,000 \\
Batch size                    & 4,096 \\
Learning rate                 & $3\times10^{-4}$ \\
Warmup steps                  & 1,000 \\
Resample interval             & 2,500 steps \\
Hardware                      & NVIDIA H100 80\,GB \\
Wall time per \sae{}          & $\approx$19\,min \\
\midrule
\multicolumn{2}{l}{\textit{Final QC}} \\
Norm-MSE (early/mid/late)     & 0.0013 / 0.0027 / 0.0073 \\
$L_0$ (all layers)            & 64.0 (exact) \\
Stably active features        & $\approx$23.5\% per layer \\
\bottomrule
\end{tabular}
\end{small}
\end{center}
\end{table}

Dead-feature fraction cycles between ${\sim}23\%$ (post-resample) and
${\sim}75\%$ (pre-resample).
This is expected for BatchTopK at $8{\times}$ expansion where each sample
activates only 0.78\% of features.
Reconstruction quality is excellent (norm-MSE ${<}0.01$) and $L_0{=}k$
exactly; the cycling is not a failure mode.

\section{Cross-Layer Feature Overlap}
\label{app:overlap}

\begin{figure}[h]
\vskip 0.1in
\begin{center}
\includegraphics[width=0.9\columnwidth]{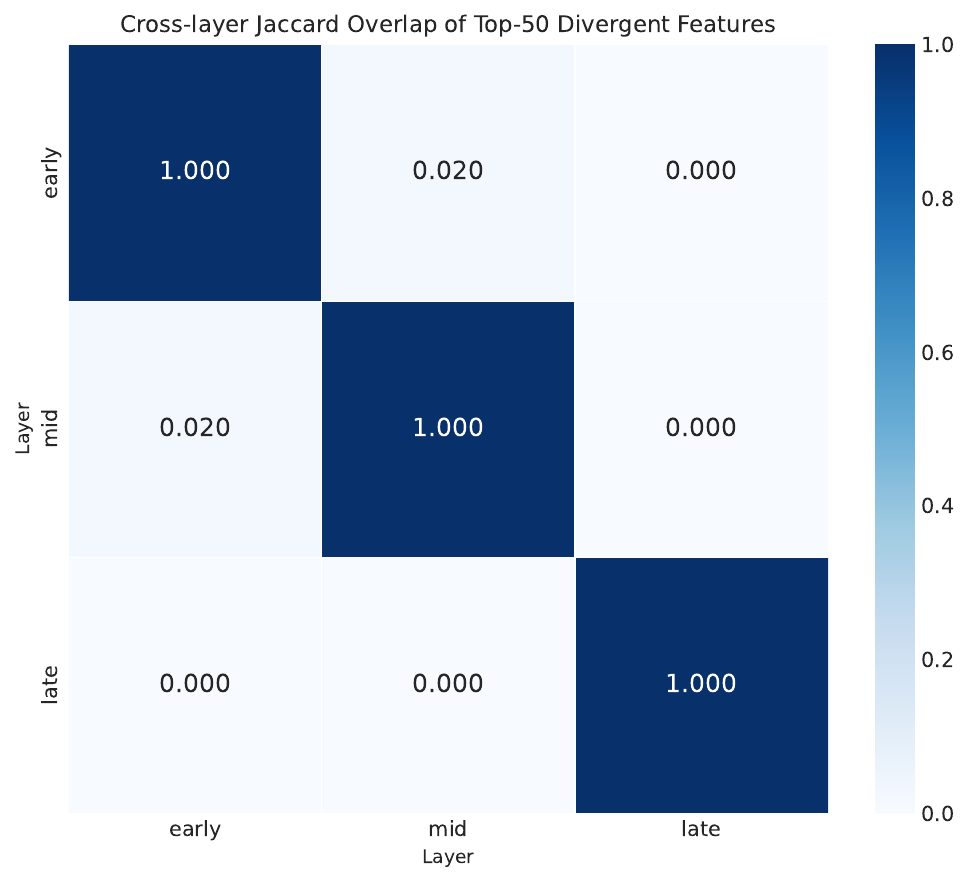}
\end{center}
\caption{\textbf{Cross-layer Jaccard overlap of top-50 \cds{} features
  (Fig.~A1).}
  Early $\cap$ mid: 1 shared feature (Jaccard 0.020, $p{=}0.037$,
  BH-FDR $q{=}0.074$, not significant after correction);
  early $\cap$ late and mid $\cap$ late: 0 shared features.
  Near-zero overlap across all layer pairs indicates that context-specific
  features at each depth are largely non-overlapping; however, given only
  50 features are selected from 8,192, this result is close to the random
  expectation and should be interpreted cautiously.}
\label{fig:crosslayer}
\vskip -0.1in
\end{figure}

\begin{table}[h]
\caption{Cross-layer Jaccard overlap of top-50 \cds{} features.
  Neither overlap survives BH-FDR correction.}
\label{tab:overlap}
\vskip 0.05in
\begin{center}
\begin{small}
\begin{sc}
\begin{tabular}{lccc}
\toprule
Layer pair        & Jaccard & $p$ (hypergeom.) & BH $q$ \\
\midrule
early $\cap$ mid  & 0.020   & 0.037            & 0.074  \\
early $\cap$ late & 0.000   & 1.000            & 1.000  \\
mid   $\cap$ late & 0.000   & 1.000            & 1.000  \\
\bottomrule
\end{tabular}
\end{sc}
\end{small}
\end{center}
\end{table}

\section{Full Steering Sweep}
\label{app:steering}

\begin{table}[h]
\caption{Complete $(\alpha,\beta)$ sweep (mid layer, $n{=}200$). Bold = best.}
\label{tab:steer_full}
\vskip 0.05in
\begin{center}
\begin{small}
\begin{tabular}{ccccc}
\toprule
$\alpha$ & $\beta$ & Med.\ \gc{} & 95\% CI              & Frac${>}0.5$ \\
\midrule
1.5 & 0.00 & 0.082 & [0.000, 0.247] & 29.0\% \\
1.5 & 0.25 & 0.052 & [0.000, 0.173] & 26.5\% \\
1.5 & 0.50 & 0.000 & [$-$0.000, 0.026] & 18.5\% \\
2.0 & 0.00 & 0.008 & [0.000, 0.107] & 29.5\% \\
2.0 & 0.25 & 0.041 & [0.000, 0.138] & 28.5\% \\
\textbf{2.0} & \textbf{0.50} & \textbf{0.112} & [0.000, 0.171] & 29.5\% \\
3.0 & 0.00 & 0.000 & [$-$0.000, 0.001] & 31.5\% \\
3.0 & 0.25 & 0.000 & [$-$0.000, 0.002] & 31.0\% \\
3.0 & 0.50 & 0.000 & [$-$0.000, 0.005] & 30.5\% \\
5.0 & 0.00 & 0.000 & [$-$0.000, 0.012] & 31.0\% \\
5.0 & 0.25 & 0.000 & [$-$0.000, 0.009] & 31.0\% \\
5.0 & 0.50 & 0.000 & [$-$0.000, 0.009] & 30.5\% \\
\midrule
Random      & --- & $-0.025$ & --- & --- \\
Direct swap & --- & 1.000    & [1.000, 1.000] & 100\% \\
\bottomrule
\end{tabular}
\end{small}
\end{center}
\end{table}

\section{Data Pipeline Details}
\label{app:data}

ATAC-seq signals were obtained via \texttt{pysam} pileup at 128\,bp
resolution, normalised by sequencing depth (reads per million), and
quantile-normalised across all six conditions.
Reference genome inputs used synthetic random one-hot sequences; JASPAR
motif scores were set to zero.
Both constants are identical across all six conditions and cancel in all
\cds{} computations.

\end{document}